\documentclass{article}
\PassOptionsToPackage{numbers,sort&compress}{natbib}
\usepackage[preprint]{neurips_2026}
\usepackage{enumitem}
\usepackage[utf8]{inputenc}
\usepackage[T1]{fontenc}
\IfFileExists{t1lmtt.fd}{}{}
\usepackage{microtype}
\usepackage{graphicx,booktabs,amsfonts,amssymb,xcolor}
\usepackage{array,tabularx,longtable,mathtools,multirow,colortbl}
\usepackage{algorithm,algpseudocode,placeins,xurl,listings,pifont}
\DeclareMathSizes{7.2}{7}{5}{5}
\definecolor{linkblue}{rgb}{0.21,0.49,0.74}
\usepackage[pagebackref,breaklinks,colorlinks,allcolors=linkblue]{hyperref}
\usepackage[capitalize]{cleveref}
\definecolor{WVPanel}{RGB}{238,235,248}
\definecolor{WVPanelLine}{RGB}{200,200,220}
\definecolor{WVBrandPurple}{RGB}{108,80,189}
\newcommand{\rsi}{R\textsuperscript{2}SI}

\newcommand{\policyname}{policy model}

\newcommand{\FinalScore}{70.85}

\newcommand{\FinalSR}{63.13}

\newcommand{\FinalGenSRTwo}{55.00}

\newcommand{\FinalLHSRTwo}{52.50}
\newcommand{\FinalMemSRTwo}{90.00}
\newcommand{\FinalOpenSRTwo}{60.00}

\newcommand{\LibTotal}{16}

\newcommand{\ApiMethods}{35}

\newcommand{\PolicyCoreScore}{32.54}

\newcommand{\PolicyOpenScore}{7.34}

\definecolor{RSIink}{HTML}{263344}
\definecolor{RSImuted}{HTML}{5F6B78}
\definecolor{RSIhair}{HTML}{C8C8DC}
\definecolor{RSIpanel}{HTML}{EEEBF8}
\definecolor{RSIpanelAlt}{HTML}{F7F5FC}
\definecolor{RSIrule}{HTML}{6C50BD}
\definecolor{RSIteal}{HTML}{2A827F}
\definecolor{RSItealL}{HTML}{E5F2F1}
\definecolor{RSIamber}{HTML}{8E6215}
\definecolor{RSIamberL}{HTML}{FBF3E3}
\definecolor{RSIgreen}{HTML}{2E8B64}
\definecolor{RSIgreenL}{HTML}{E7F3EC}
\definecolor{RSIblue}{HTML}{2C65A6}
\definecolor{RSIblueL}{HTML}{EAF1F9}

\newcolumntype{R}[1]{>{\raggedleft\arraybackslash}p{#1}}

\graphicspath{{figures/}}
\newcolumntype{L}[1]{>{\raggedright\arraybackslash}p{#1}}
\newcolumntype{Y}{>{\raggedright\arraybackslash}X}
\newcommand{\hcell}[1]{\begin{tabular}[b]{@{}c@{}}#1\end{tabular}}

\newcommand{\grouphead}[1]{\textcolor{WVBrandPurple}{\textit{#1}}}
\makeatletter
\providecommand{\theHALG@line}{}
\renewcommand{\theHALG@line}{\thealgorithm.\arabic{ALG@line}}
\makeatother
\hypersetup{pdftitle={R2SI: Recursive Robot Self-Improvement for Generalizable Embodied Agents},pdfsubject={Harness-level self-improvement for transferable and cumulative embodied intelligence},pdfkeywords={R2SI, robotics, recursive self-improvement, RSI, robotic agents, embodied intelligence, robot manipulation, shared skills, RoboDojo}}
\title{\rsi{}: Recursive Robot Self-Improvement for Generalizable Embodied Agents}

\author{%
  \normalfont\bfseries Honglin Zhang\textsuperscript{1,*}\quad Xvyuan Liu\textsuperscript{1,*}\quad Zhaolu Wang\textsuperscript{2,*}\quad Wentao Jiang\textsuperscript{3,*,\textsection} \\[0.18em]
  \normalfont\bfseries Zhiheng Zheng\textsuperscript{1,\textdaggerdbl}\quad Yuwei Du\textsuperscript{1,\textdaggerdbl}\quad Chunjia Zhu\textsuperscript{1,\textdaggerdbl}\quad Zinuo Zhang\textsuperscript{1,\textdaggerdbl} \\[0.18em]
  \normalfont\bfseries Changxi Wen\textsuperscript{1,\textdaggerdbl}\quad Shengyuan Wang\textsuperscript{1,\textdaggerdbl}\quad Xiaoqian Qi\textsuperscript{1,\textdaggerdbl}\quad Xin Jin\textsuperscript{2} \\[0.18em]
  \normalfont\bfseries Zhaokun Yue\textsuperscript{2}\quad Haisheng Su\textsuperscript{2}\quad Fengli Xu\textsuperscript{1}\quad Wei Wu\textsuperscript{2} \\[0.18em]
  \normalfont\bfseries Chen Gao\textsuperscript{1,\textdagger}\quad Yong Li\textsuperscript{1,\textdagger} \\[0.50em]
  {\normalfont\normalsize \textsuperscript{1}\,Tsinghua University} \\[0.10em]
  {\normalfont\normalsize \textsuperscript{2}\,Manifold AI \quad \textsuperscript{3}\,Xi'an Jiaotong University} \\[0.35em]
  {\normalfont\small \textsuperscript{*}\,Equal contribution. \quad \textsuperscript{\textdaggerdbl}\,Equal contribution. \quad \textsuperscript{\textdagger}\,Corresponding authors.} \\[0.15em]
  {\normalfont\small \href{mailto:chgao96@gmail.com}{\texttt{chgao96@gmail.com}}\quad \href{mailto:liyong07@tsinghua.edu.cn}{\texttt{liyong07@tsinghua.edu.cn}}} \\[0.15em]
  {\normalfont\small \textsuperscript{\textsection}\,Work done during a research internship at Tsinghua University.}
}
\hypersetup{pdfauthor={Honglin Zhang, Xvyuan Liu, Zhaolu Wang, Wentao Jiang, Zhiheng Zheng, Yuwei Du, Chunjia Zhu, Zinuo Zhang, Changxi Wen, Shengyuan Wang, Xiaoqian Qi, Xin Jin, Zhaokun Yue, Haisheng Su, Fengli Xu, Wei Wu, Chen Gao, Yong Li}}

\begin{document}
\raggedbottom
\maketitle
\begin{abstract}
A central challenge in robot learning is to turn experience from individual trials into procedures that transfer across tasks and robots. We introduce \textbf{\rsi{}} (Recursive Robot Self-Improvement), which iteratively refines the instructions, tools, and execution settings shared across tasks while keeping model weights fixed. First, we separate retrieved demonstrations for the current task from persistent skills that guide future trials. Second, we use these skills to compose geometric tools and bounded policy calls, then verify their effects using physical feedback. Third, we design a recursion agent that identifies recurring failures across episodes and proposes revisions to the shared system. We test each revision against the current system under matched initial conditions before deciding whether to retain it. On RoboDojo, \rsi{} raises Overall Score from 56.69 with the initial system to \FinalScore{} (+14.16 points) and improves Score on eight tasks held out from iteration from 55.00 to 69.13 (\FinalOpenSRTwo\% success). After identical interface adaptation to a single Franka Panda in RoboCasa365, success rises from 62\% with the initial system to 72\% with the evolved system (+10 percentage points).

\end{abstract}
\suppressfloats[t]
\begin{figure*}[t]
  \centering
  \includegraphics[width=\textwidth]{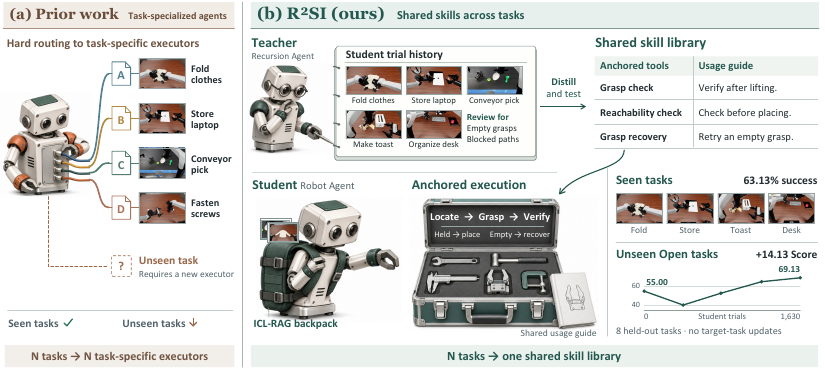}
  \caption{\textbf{From local robot trials to shared procedures.}
  A failed action can motivate a reusable check and recovery rule. \rsi{} compares such
  revisions across episodes, then uses retained rules and tools with live observations
  on later tasks. The same execution system serves different tasks and can carry its
  acquired procedures to another robot after adapting the physical interface.}
  \label{fig:teaser}
\end{figure*}

\section{Introduction}
\label{sec:introduction}

A robot asked to put a cup on a shelf may execute every command and still leave the cup on the table. Approaching from a different angle might fix this particular grasp. Checking whether the object moves with the gripper after a short lift can also catch failed grasps when packing a box or clearing a table. Which lessons from an individual trial should a robot retain for future tasks, and how can it tell when they apply?

Self-improving agents draw lessons from earlier attempts~\citep{shinn2023reflexion,wang2023voyager,wei2026evoharness}. SimplEvo refines a separate working memory for each task~\citep{yao2026simplevo}. Other robotic systems share program repairs~\citep{lu2026aspire}, organize skills hierarchically~\citep{wen2026roborsi}, or jointly evolve code and skills~\citep{song2026embodiedrsi}. We focus on deciding when a local fix should change the execution system used by all tasks. We identify recurring failures across episodes, express the proposed remedy as a rule triggered by observable conditions, and test it on matched trials that also check for regressions on other tasks.

Sharing physical experience across tasks poses three challenges. \textbf{First, demonstrations couple procedures to specific tasks and scenes.} A trajectory records one way to satisfy a particular goal with a particular object arrangement. Identifying a reusable procedure requires separating the requirements of the operation from choices specific to that example. \textbf{Second, the applicability of a learned procedure depends on physical conditions.} Even when two tasks require the same operation, changes in geometry, contact, or reachability can change whether the operation is feasible and what effect it has. We need live measurements to determine when and how to apply the procedure and to verify its effect. \textbf{Third, evidence from local trials is biased by the tasks and initial states sampled during iteration.} Each conclusion about why a trial succeeded or failed depends on the conditions under which it was observed. A local record provides limited evidence for deciding which lesson will hold elsewhere.

We introduce \textbf{\rsi{}} (Recursive Robot Self-Improvement, Figure~\ref{fig:teaser}) to make experience from one task improve execution on others. We organize the system around a Robot Agent (student) and a Recursion Agent (teacher). We equip the student with retrieved task context and shared skills, ground its actions in physical tools and feedback, and use the resulting records for cross-episode comparison by the teacher. We retain validated revisions in the shared harness of instructions, tools, and execution settings for subsequent tasks. This cycle accumulates experience while keeping the reasoning and policy model weights fixed.

\begin{itemize}[leftmargin=*]
\setlength{\itemsep}{2pt}
\item \textbf{Dual-Track Experience Extraction} (Section~\ref{sec:icl_engine}). We separate dynamically retrieved task demonstrations from persistent shared skills. The first track provides a concrete task example; the second captures reusable conditions, operations, checks, and recovery across tasks.
\item \textbf{Physically Grounded Hierarchical Skill Orchestration} (Section~\ref{sec:inner}). We use shared skills to guide program generation, compose three-dimensional geometric tools, and invoke native control or bounded policies. Structured physical receipts support verification and adaptation to the current scene.
\item \textbf{Cross-Episode Experience Abstraction} (Section~\ref{sec:outer}). We use the Recursion Agent to compare multi-task trial histories, diagnose recurring failures, and abstract candidate updates. We compare each candidate with the current harness under matched initial conditions to decide whether to retain, revise, or reject it.
\end{itemize}

\begin{samepage}
\paragraph{Contributions} We make three contributions.
\begin{itemize}[leftmargin=*]
\setlength{\itemsep}{2pt}
\item We introduce a framework for cross-task embodied self-improvement, in which local robot trials lead to revisions to one execution system shared by all tasks.
\item We address the challenges of reusing procedures, applying them under different physical conditions, and drawing lessons from local evidence through dual-track experience extraction, physically grounded hierarchical skill orchestration, and cross-episode experience abstraction.
\item We quantify how much the shared system improves and how well its procedures transfer. On RoboDojo, \rsi{} raises Overall Score from 56.69 with the initial harness to \FinalScore{} (+14.16 points) and raises Score on eight Open tasks excluded from iteration from 55.00 to 69.13 (+14.13 points, \FinalOpenSRTwo\% success). After identical interface adaptation to a single Franka Panda in RoboCasa365, success rises from 62\% with the initial harness to 72\% with the evolved harness (+10 percentage points).
\end{itemize}
\end{samepage}

\section{Related Work}
\label{sec:related}

Robot control models determine how a robot executes a task and responds to feedback. Work on self-improving embodied agents asks how experience from those executions changes subsequent behavior. Together, these areas frame our question of how improvement can carry across tasks.

\paragraph{Robot Control Models}
Vision-language-action models such as RT-2~\citep{brohan2023rt2}, OpenVLA~\citep{kim2024openvla}, $\pi_0$~\citep{black2024pi0}, GR00T~\citep{nvidia2025grootn1,nvidia2026groot2}, SmolVLA~\citep{shukor2025smolvla}, and Meituan-Robotics-0~\citep{meituan2026mr0} map visual observations and instructions to actions. Cross-embodiment datasets broaden the experience available to these policies~\citep{padalkar2023openx}. World action models such as DreamZero~\citep{ye2026dreamzero}, Fast-WAM~\citep{yuan2026fastwam}, Video Prediction Policy 2~\citep{guo2026vpp2}, and WorldScape Policy~\citep{su2026worldscape,su2026worldscape2} combine prediction and control. Programmatic and skill-based agents use language reasoning to select feasible operations, specify spatial objectives, or generate executable code~\citep{ahn2022saycan,huang2023voxposer,liang2022code}. RoboDawn~\citep{guo2026robodawn} uses visual feedback to revise decisions, and RoboICL~\citep{liu2026roboicl} conditions decisions on demonstrations and episode memory. Recent work studies direct model control, agents as policies, compact context, and reusable control runtimes~\citep{zhang2026gpt6robot,jia2026agentpolicy,si2026pyrua,gao2026hexashell,wang2026auriga,wang2026justrua,yuan2026unirobot}. Other systems coordinate model reasoning, policy execution, and recovery~\citep{xiaomi2026omnibrain,xu2026harness,nvidia2026groot2} or train reasoning on simulated interaction~\citep{tang2026rurl}. We use programmatic control and bounded policy calls as operations our shared agent can compose and verify.

\paragraph{Self-Improving Embodied Agent Systems}
Reflexion, Voyager, and Evo-Harness show how verbal feedback, executable skills, and shared guidance can accumulate across attempts~\citep{shinn2023reflexion,wang2023voyager,wei2026evoharness}. EmbodiedEvo and Embodied Turing Machines evolve code, lessons, and stateful programs~\citep{li2026embodiedevo,hu2026coap}. PyRUA-REAL, RoboDoctor, and ESI study physical adaptation and agent--policy improvement~\citep{wang2026pyruareal,yu2026robodoctor,cai2026esi}. SenseNova-RoboRSI provides a common runtime for embodied evaluation and iterative harness and model development~\citep{opensensenova2026roborsi}.

SimplEvo evolves textual working memory separately for each task while holding its tools fixed~\citep{yao2026simplevo}. ASPIRE uses program search to validate repairs that later tasks can retrieve from a shared library~\citep{lu2026aspire}. RoboRSI localizes failures and revisions to responsible branches in a task--skill hierarchy and supports reuse through shared skills~\citep{wen2026roborsi}. EmbodiedRSI selects informative trials through a hypothesis graph and uses them to co-evolve code and skills and learn memory management~\citep{song2026embodiedrsi}.

The scope of generalization depends on what each system shares and how it is evaluated. SimplEvo's learned memory is tied to the task that produced it. ASPIRE evaluates a fixed library on unseen simulated tasks and uses target-task execution feedback to debug programs when transferring across embodiments~\citep{lu2026aspire}. RoboRSI shares skills within a hierarchy and evaluates the frozen library on perturbed tasks~\citep{wen2026roborsi}. EmbodiedRSI tests unseen task compositions and transfers its evolved harness to a physical robot with a policy fine-tuned for the target tasks~\citep{song2026embodiedrsi}. We accumulate revisions to the instructions and tools used by one Robot Agent across the task pool. We evaluate the resulting system on tasks excluded from reflection, revision, and version selection, and compare the initial and evolved harnesses after adapting both to the same interface on a different robot.

Table~\ref{tab:related_comparison} summarizes the reported evidence for cross-task experience sharing, held-out-task generalization, and direct embodiment transfer.

\begin{table}[!htbp]
\centering
\providecommand{\rwyes}{\textcolor{RSIgreen}{\ding{51}}}
\providecommand{\rwno}{\textcolor{red!65!black}{\ding{55}}}
\caption{Comparison of learning, generalization, and transfer capabilities in self-improving agents. \rwyes: demonstrated; \rwno: not demonstrated.}
\label{tab:related_comparison}
\small
\setlength{\tabcolsep}{5pt}
\renewcommand{\arraystretch}{1.15}
\begin{tabularx}{\linewidth}{@{}L{0.28\linewidth}*{3}{>{\centering\arraybackslash}X}@{}}
\toprule
Method & \hcell{Cross-Task\\Experience Sharing} & \hcell{Generalization to\\Held-Out Tasks} & \hcell{Direct Embodiment\\Transfer}\\
\midrule
Reflexion~\citep{shinn2023reflexion} & \rwno & \rwno & \rwno\\
Voyager~\citep{wang2023voyager} & \rwyes & \rwyes & \rwno\\
Evo-Harness~\citep{wei2026evoharness} & \rwyes & \rwyes & \rwno\\
ASPIRE~\citep{lu2026aspire} & \rwyes & \rwyes & \rwno$^{a}$\\
RoboRSI~\citep{wen2026roborsi} & \rwyes & \rwno$^{b}$ & \rwno\\
EmbodiedRSI~\citep{song2026embodiedrsi} & \rwyes & \rwno$^{c}$ & \rwyes$^{d}$\\
SimplEvo~\citep{yao2026simplevo} & \rwno & \rwno & \rwno\\
\midrule
\rowcolor{RSIpanelAlt}\textbf{\rsi{} (ours)} & \rwyes & \rwyes & \rwyes\\
\bottomrule
\end{tabularx}
\par\smallskip
\parbox{\linewidth}{\footnotesize Cross-task experience sharing means that lessons from one task become available to others during learning. Generalization to held-out tasks tests the resulting agent on tasks excluded from iteration. Direct embodiment transfer tests the frozen guidance or harness on a different robot after interface adaptation.\\[2pt]
$^{a}$ ASPIRE uses target-task execution feedback to debug programs. $^{b}$ RoboRSI reports a frozen evaluation on perturbed tasks and reuse beyond individual skills' development sets. $^{c}$ EmbodiedRSI's unseen compositions are defined by pretraining coverage, with evaluation seeds held out from harness evolution. $^{d}$ The transferred harness is frozen and runs on a policy fine-tuned for the target tasks.}
\end{table}

\section{The \texorpdfstring{\rsi{}}{R2SI} System}
\label{sec:framework}

\subsection{System Overview}
\label{sec:harness}\label{sec:initialization}\label{sec:problem}

\begin{figure*}[t!]
\centering
\includegraphics[width=\linewidth]{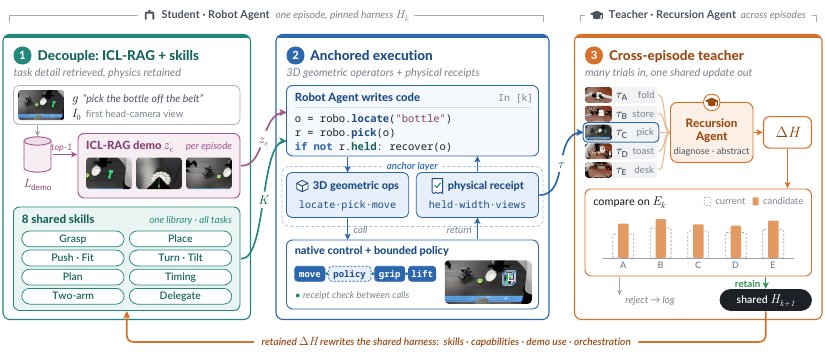}
\caption{\textbf{How \rsi{} updates a shared execution system.} We separate task examples from shared skills, ground the Robot Agent's programs in physical tools and feedback, and use the Recursion Agent to abstract and compare updates across episodes. We retain validated revisions in the harness used by later tasks.}
\label{fig:framework}
\end{figure*}

We organize \rsi{} as a teacher--student system with three connected components (Figure~\ref{fig:framework}). We first separate retrieved task context from persistent shared skills, then ground their execution in a hierarchy of physical tools and feedback. We use the resulting trial records to abstract and compare updates across episodes, and carry retained revisions into the shared harness for subsequent tasks.

\paragraph{Dual-Track Experience Extraction}
At the start of episode $e$, we provide the Robot Agent (student) with an instruction $g$ and retrieve a task example from the fixed demonstration library $\mathcal L_{\mathrm{demo}}=\{\xi_i\}$. We keep this example as task context and express persistent shared skills through applicability conditions, operations, checks, and recovery. Together with Memory rules, executable tools, demonstration-context construction, and execution settings, these skills form the shared harness $\mathcal H$. We pin each episode to its initial system version $\rho=(\mathcal H,\pi)$, where $\pi$ is the fixed reactive policy. We describe how we combine the two experience tracks in Section~\ref{sec:icl_engine}.

\paragraph{Physically Grounded Hierarchical Skill Orchestration}
At step $t$, we condition the Robot Agent on current camera views and robot state $o_t=(I_t,s_t)$ to generate a program $u_t$. We use shared skills to guide this program, compose geometric tools from live measurements, and execute through native control or bounded policy calls. Structured receipts return results, errors, and fresh observations for verification. We retain the instruction, initial condition, version, observations, programs, receipts, terminal outcome, action counts, action budget, and progress score in the completed episode record $\tau$. Section~\ref{sec:inner} details this execution hierarchy and its feedback.

\paragraph{Cross-Episode Experience Abstraction}
We use the Recursion Agent to compare completed records $\tau$ from the iteration task pool $\mathcal G_{\mathrm{iter}}$, relate recurring outcomes to their physical conditions, and propose revisions to shared guidance, tools, or settings. We compare candidates with the current harness on selected development tasks under matched initial conditions and retain useful revisions for subsequent tasks. Section~\ref{sec:outer} describes this cross-episode abstraction and comparison process.

\paragraph{Scope of updates}
We initialize the system with demonstration retrieval, a general Code-as-Policies (CaP) library, and textual guidance. We always load eight skills with Memory rules, a generated API reference, and tool notes, and make three additional skills available on demand. We allow revisions to shared guidance, Python capabilities, demonstration presentation, and execution settings such as checklists, reasoning allocation, and error handling. We express shared applicability through observable geometry, contact state, task stage, and execution feedback. During iteration, we keep the model weights, agent roles, environment interfaces, demonstration corpus and retrieval ranking, and execution sandbox fixed. We reset episode-local programs and workspace state after each episode and use a frozen system for final evaluation.

\subsection{Dual-Track Experience Extraction}
\label{sec:icl_engine}

We extract experience along two tracks to separate a demonstration's task-specific sequence from reusable procedural guidance. In the first track, we retrieve one demonstration as episode-specific context through ICL-RAG. In the second, we maintain shared skills that accumulate across tasks and specify applicability conditions, operations, checks, and recovery. At each decision, we combine the task example with these skills and current measurements to generate a program for the present scene. This separation keeps example-specific choices in the retrieved context while allowing shared procedures to evolve across tasks. Section~\ref{sec:inner} explains how we ground the resulting programs in physical execution; Section~\ref{sec:outer} explains how we select shared updates from their outcomes.

\begin{figure}[t]
\centering\includegraphics[width=\linewidth]{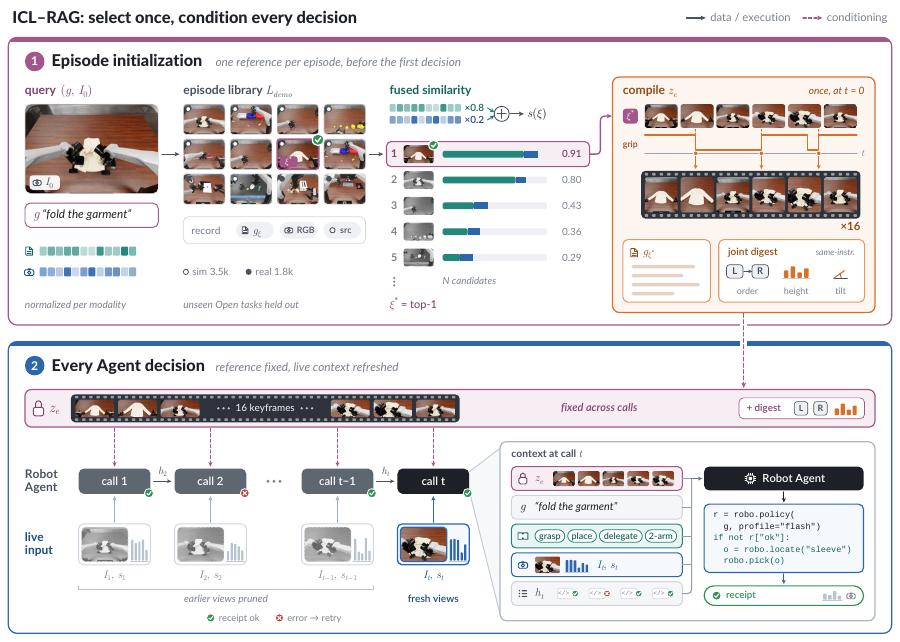}
\caption{\textbf{ICL-RAG: retrieve once per episode, condition every decision.} The instruction and first head-camera frame form one query; a fixed $0.8/0.2$ text--image similarity ranks the shared library, and one source episode is compiled once per episode into a 16-image reference package prepended to every planning request while live observations are pruned. A same-instruction simulated source takes its images at gripper events and adds a joint-record digest; other sources keep images only. The code card illustrates a generated cell. No task catalog or per-task template enters the query.}
\label{fig:icl}
\end{figure}

\paragraph{Retrieving and compiling task context}
We retrieve from a fixed library of 3{,}500 simulated and 1{,}800 real demonstrations, excluding the task pool reserved for new-task evaluation. We refer to retrieval-augmented in-context learning as ICL-RAG (Figure~\ref{fig:icl}). We query the RoboDojo-native neural backend with the instruction $g$ and initial head-camera image $I_0$, and rank sources by normalized task and initial-image embeddings:
\begin{equation}
\begin{aligned}
s(\xi;g,I_0)&=0.8\langle e_g,e_{g_\xi}\rangle
             +0.2\langle e_{I_0},e_{I_{\xi,0}}\rangle,\\
\xi^*&=\arg\max_{\xi\in\mathcal L_{\mathrm{demo}}}s(\xi;g,I_0).
\end{aligned}
\label{eq:icl_retrieve}
\end{equation}
We use the scene term to break ties between matching instructions, select the top complete episode once before the first decision, and compile it under image and text budgets,
\begin{equation}
z_e=\operatorname{Compile}(\xi^*;r,B,p_{\mathrm{src}}),
\label{eq:icl_compile}
\end{equation}
where $r$ is the representation recipe, $B$ the image-count and text-length limits, and $p_{\mathrm{src}}$ the source robot and geometry conventions. We prepend a package of 16 camera- and frame-labeled reference images to every planning request before live images and robot state. For a simulated source with the same instruction, we sample reference images at gripper opening and closing events and add a text summary of the recorded joint trajectory: arm choice, operation order, height, tilt, and stroke. For cross-instruction sources, including all Open references, we provide images only. We keep the raw source-state sequence outside the agent's context and compute execution arguments from the current scene. We hold the reference package fixed within an episode, prune older live observations, and use current images and state to supply each command's measurements. We apply the same retrieval and prompt-construction rules to all tasks. The instruction-match condition determines whether we include a joint-trajectory summary; it does not select a task-specific executor. We separately test reference context and textual guidance in Section~\ref{sec:ablation}.

\subsection{Physically Grounded Hierarchical Skill Orchestration}
\label{sec:inner}\label{sec:cap}

With task context and shared skills separated, we organize physical execution into three levels. At the top, we use shared skills to guide the Robot Agent's program generation. In the middle, we compose three-dimensional geometric tools and structured physical receipts to instantiate operations from live measurements and verify their effects. At the bottom, we execute through native control and bounded policy calls. This hierarchy connects reusable procedures to the geometry, contact state, and control interface of each scene and robot. We record the resulting physical evidence for cross-episode abstraction in Section~\ref{sec:outer}.

\paragraph{From shared guidance to live control}
At decision step $t$, we construct the Robot Agent\textquotesingle s context as
\begin{equation}
c_t=(g,o_t,\mathcal K_e,\mathcal T_{\mathrm{desc}},h_t,z_e),
\label{eq:context}
\end{equation}
where $\mathcal K_e$ is the textual guidance loaded from the episode's pinned harness $\mathcal H$, $\mathcal T_{\mathrm{desc}}$ is the API description of that harness's executable tools, $h_t$ records decisions and feedback, and $z_e$ is the fixed reference. We obtain $\mathcal K_e$ and $\mathcal T_{\mathrm{desc}}$ as guidance and tool-description views of the same shared harness version. We keep Memory rules as written conventions, distinct from $h_t$ and the Python workspace, and make three further skills readable on demand. Together, the skills cover planning, grasping, release, contact, rotation, timing, two-arm coordination, and delegation.

We use Code as Policies~\citep{liang2022code} as the programmatic execution unit. At each decision, we have the Robot Agent write one cell through the single model-facing tool \texttt{python(checklist, code)} into a persistent per-episode workspace. Cells combine perception, control, and policy calls with sequences, conditions, loops, and \texttt{try}/\texttt{except} recovery; each \texttt{robo} call blocks and returns into the cell, and the cell's receipt (output, final value, errors, per-call results, executed native steps, and fresh views after motion or on request) returns to the Agent. We run routine checks in code (arrival and gripper-width stabilization, the gripper width after a short lift, re-measuring a released object) and assign task-level decisions, semantic checkpoints, and uncertain outcomes to the Agent, with independent visual review available on request. The composite \texttt{pick}, for example, plans reachability of grasp and set-down point, re-aims from the wrist camera, retries a blocked approach from above or with a narrower jaw, re-closes after an empty grasp, and checks the hold. Episode-local code composes such capabilities with live measurements; improvement persists only through accepted shared changes, and decomposition, checks, and recovery carry over to another embodiment once interfaces are adapted.

\paragraph{From execution to reusable feedback}
We expose operation outcomes, errors, returned state, action counts, and fresh views through structured receipts. We use these observations for the student's next decision and retain them alongside images and code in the episode record available to the teacher. This feedback connects a general check to observable physical evidence: we can diagnose a grasp or recovery rule across episodes while each student's program supplies the scene-specific measurements. We use geometry and verification for native control and return bounded policy execution to the same program-level checking process.

\paragraph{Bounded delegation and verification}
\label{sec:reactive}
We train the reactive \policyname{} on official RoboDojo data, excluding Open tasks, and use it in frozen evaluation. Given RGB observations, robot state, and the instruction, we obtain an action chunk,
\begin{equation}
a_{t:t+m-1}=\pi(o_{\le t},g),
\label{eq:reactive}
\end{equation}
where $m$ is the number of actions in the chunk. A bounded \texttt{robo.policy} call applies its chunks on per-step native observations without consulting the Agent, returns to the cell, and clears stale scene and holding assumptions so later geometric control re-measures; compatible consecutive calls keep policy history, reset by intervening motion or a changed instruction. The policy receives current images, joint state, and the original instruction, which the delegation skill says to pass verbatim, keeping plans, references, and skills agent-side. Each decision selects
\begin{equation}
u_t=\Pi_{\mathrm{robot}}(c_t;\rho),\qquad
d_t\subseteq\{\mathrm{tool},\mathrm{reactive}\},
\label{eq:delegation}
\end{equation}
where $u_t$ is the cell written at step $t$ and $d_t$ records the routes it calls: control tools, the reactive model, both, or neither. We expose each choice to the teacher through its arguments, returned state, and surrounding checks. The always-loaded delegation skill (revised in iteration; the on-demand \texttt{policy-applicability} text stays initial) defines the operating regime, hand-over, post-call checks, and takeover conditions, and requires each call to be justified by the current observation and an expected next change. We use the current-view profile (\texttt{profile="flash"}) for continuous local actions with a single visible target and generous tolerance, and the history profile (\texttt{profile="memory"}) to keep a short observation context across consecutive calls for actions whose required history it covers. Fine insertion, required contact poses, property comparison, order rules, and moving-target matching default to native tools. The library has \LibTotal{} entries exposing \ApiMethods{} public methods through one Python tool.

\subsection{Cross-Episode Experience Abstraction}
\label{sec:outer}\label{sec:autonomy}

Having separated the two experience tracks and grounded execution in physical feedback, we use the Recursion Agent (teacher) to abstract shared updates from trial histories across tasks. A failure can suggest a repair even when its cause is specific to the sampled task or initial state. We therefore combine local diagnosis with comparisons on selected development tasks. We construct the teacher's context $\mathcal D_{\mathrm{ref}}$ from completed episode records $\tau$ in the iteration pool and candidate-comparison outcomes, so each diagnosis can draw on more than the current student's episode. At outer round $k$, we obtain new records from selected tasks $\mathcal S_k\subseteq\mathcal G_{\mathrm{iter}}$. A round can cover only part of the pool; we use broader milestone evaluations to measure progress across task families.

\paragraph{Diagnose and abstract}
We use the teacher to inspect trajectories, generated code, structured tool feedback, and terminal outcomes for recurring failures or inefficiencies: an unsupported grasp assumption, a poor operation order, an ineffective retry, or unsuitable policy delegation. We relate the proposed cause to observable evidence and express a candidate update through shared applicability conditions, operations, or checks.
\begin{equation}
\widetilde{\mathcal H}=\operatorname{ProposeHarness}(\mathcal H,\mathcal D_{\mathrm{ref}}).
\label{eq:revise}
\end{equation}
An empty grasp, for example, can motivate a grasp-state check followed by conditional recovery; difficulty carrying a long object can motivate pacing and path checks parameterized by its measured extent. We express the retained rule through a recurring physical condition so that later tasks can instantiate it in their own scenes. We use the student to collect single-episode execution evidence and the teacher to perform cross-episode abstraction.

\paragraph{Compare and retain}
We compare the candidate $\widetilde{\rho}=(\widetilde{\mathcal H},\pi)$ with the current Robot Agent on a selected set $E_k$ of iteration tasks with matched initial conditions.
\begin{equation}
\operatorname{Accept}(\widetilde{\rho},\rho)=\operatorname{Evaluate}(\widetilde{\rho},\rho;E_k).
\label{eq:accept}
\end{equation}
We choose the comparison scope from the hypothesis and regression probes, and use Score, success, execution validity, action cost, and observed failure modes to decide whether to retain, revise, or reject a candidate. We thus check a proposed rule beyond the observation that motivated it and deploy retained revisions as the shared version for subsequent episodes. We record candidates, comparison scopes, outcomes, and decisions so that rejected changes also inform later hypotheses. We distinguish the outer revision index $k$ from the empirical iteration axis, which counts completed executions.

\paragraph{How experience persists}
We retain experience in changes to how later programs are constructed and executed. Manipulation guidance specifies grasp, contact, release, and rotation checks; planning guidance organizes timing, coordination, and delegation; executable capabilities implement the corresponding operations. We observe revisions such as destination-reachability checks, empty-grasp recovery, carried-object pacing, explicit skill applicability conditions, improved demonstration summaries, and independent initial checklists. We reset episode-local code and workspace state at episode end and carry cross-task improvement through accepted shared updates. We keep Open tasks outside reflection, revision, and version selection, and evaluate transfer to them in Section~\ref{sec:iteration}. We deploy retained updates through the execution hierarchy in Section~\ref{sec:inner}, closing the loop from physical trials to shared experience and back to execution.

\section{Experiments}
\label{sec:experiments}\label{sec:exp_setup}\label{sec:main}

Our experiments address three questions about how robots use experience from earlier trials.
\begin{itemize}[leftmargin=*,itemsep=2pt,topsep=3pt,parsep=0pt]
\item \textbf{RQ1. Does the shared agent improve across tasks?} We compare the frozen system with reported baselines (Section~\ref{sec:aggregate}) and evaluate the initial and evolved systems on the main benchmark and eight held-out tasks (Section~\ref{sec:iteration}).
\item \textbf{RQ2. How do retrieved demonstrations and shared skills contribute?} We remove the retrieved example or one of two groups of textual skills under matched initial conditions (Section~\ref{sec:ablation}).
\item \textbf{RQ3. Do the learned procedures transfer to another robot without further task-specific optimization?} We compare the initial and evolved harnesses after the same interface adaptation (Section~\ref{sec:robocasa}).
\end{itemize}

\subsection{Evaluation Setup}
We evaluate the frozen system through RoboDojo's official observation, action, episode-closure, and scoring interfaces~\citep{robodojo2026protocol} on held-out layouts. The main experiment covers 46 variants: 12 standard and 12 randomized Generalization variants, eight Precision, eight Long-Horizon, and six Memory tasks; eight Open tasks are reserved for zero-shot transfer. Completed task failures contribute their recorded official Score and count as failures for SR. Score measures native task progress from 0 to 100 and SR binary success in percent. Following the official aggregate~\citep{robodojo2026leaderboard}, Overall weights Generalization (standard and randomized halves equally), Precision, Long-Horizon, and Memory equally; Open is separate. Our standalone \policyname{} baseline is aggregated by the same rule. The Robot Agent uses GPT-6 Astra at high reasoning effort, with extra-high effort for the first two decisions and up to five replanning decisions after a failed goal; three independent initial checklists, sampled at high effort, are shown to the acting agent. All variants and ablations share the model-request and code-cell limits. The official client enforces each task's native action budget.

\paragraph{Robot interface}
RoboDojo observations are $o_t=(I_t^{\mathrm{head}},I_t^{\mathrm{wrist}},s_t)$, with head-camera RGB, two wrist RGB views, and joint and gripper proprioception. Calibrated cameras and a fixed robot description provide geometry and kinematics. The official client enforces the native action budget $N_e$, closes episodes, and records outcomes; all native actions, including waits and recovery motions, count toward the budget.

\paragraph{Student configuration}
\label{sec:policy_usage}\label{sec:icl_evaluation}
In full-system evaluation, the student receives a 16-image reference package routed by instruction match: a same-instruction match supplies joint-record digests, while other tasks, including all Open tasks, receive cross-instruction visual context. Control stays at the program level: generated Python composes perception, planning, and action tools and checks their results, and delegates bounded local motions to the \policyname{} under that plan and verification.

\begin{table}[t]
\centering\small
\caption{\textbf{General-agent comparison on the four RoboDojo main-experiment categories} (Score and SR, \%). Overall is the equal-weight mean of Generalization, Precision, Long-Horizon, and Memory; Open is evaluated separately. Baseline scores follow the official leaderboard~\citep{robodojo2026leaderboard}, and external Agents are grouped by the leaderboard\textquotesingle s task-specific-design and privileged-information annotations; row citations identify papers or official releases and benchmark entries. \rsi{}-preview is our earlier public release, listed on the official leaderboard as WorldScape-\rsi{}. $^{*}$Our RoboDojo-trained model (Section~\ref{sec:reactive}). Rows are ordered by Overall Score within each group; bold marks each group\textquotesingle s maximum per column. $^{\ddagger}$Our frozen system, grouped by its shared design (one prompt and library for all variants) and scored in our evaluation with the official RoboDojo client. $^{\dagger}$Provider-reported overall Score linked by RoboDojo on 17 November 2026, without SR or category breakdown. Dashes mark unavailable or inapplicable values.}
\label{tab:leaderboard}
\fontsize{7.2}{8.5}\selectfont\setlength{\tabcolsep}{2pt}\renewcommand{\arraystretch}{1.15}
\newcommand{\agentmodel}[2]{\raisebox{-0.18em}{#1}\hspace{0.3em}#2}
\providecommand{\spanpair}[1]{\multicolumn{2}{c}{\makebox[0pt][c]{#1}}}
\begin{tabularx}{\linewidth}{@{}L{0.18\linewidth}L{0.115\linewidth}L{0.155\linewidth}*{10}{>{\centering\arraybackslash}X}@{}}
\toprule
 & & & \spanpair{Overall} & \spanpair{Generalization} & \spanpair{Precision} & \spanpair{Long-Horizon} & \multicolumn{2}{c@{}}{\makebox[0pt][c]{Memory}}\\
\cmidrule(lr){4-5}\cmidrule(lr){6-7}\cmidrule(lr){8-9}\cmidrule(lr){10-11}\cmidrule(lr){12-13}
Method & Type & Agent backbone & Score & SR & Score & SR & Score & SR & Score & SR & Score & SR\\\midrule
\rowcolor{RSIpanelAlt}\multicolumn{13}{@{}l}{\grouphead{Policy Models}}\\
\policyname{}$^{*}$ & Policy & \textemdash & 32.54 & 26.01 & 30.48 & 23.57 & 27.80 & 21.87 & 32.41 & 19.27 & 39.48 & 39.33\\
Era0-Preview~\citep{robotera2026era0} & Policy & \textemdash & 46.23 & \textbf{40.05} & 42.55 & 36.06 & 38.23 & 31.83 & 48.98 & \textbf{38.42} & 55.17 & 53.89\\
VPP2~\citep{guo2026vpp2} & Policy & \textemdash & 47.93 & 39.31 & 36.39 & 29.50 & \textbf{43.03} & \textbf{35.17} & \textbf{56.28} & 37.00 & 56.01 & 55.56\\
WALL-OSS-1.0-lite~\citep{xsquare2026walloss} & Policy & \textemdash & \textbf{48.05} & 38.82 & \textbf{46.66} & \textbf{37.94} & 38.16 & 29.08 & 49.94 & 32.25 & \textbf{57.42} & \textbf{56.00}\\
\midrule
\rowcolor{RSIpanelAlt}\multicolumn{13}{@{}l}{\grouphead{Task-Specialized or Privileged Agents}}\\
PhysicalRSI~\citep{hku2026physicalrsi} & Agent + policy & \agentmodel{\includegraphics[width=1.1em,height=1.1em,keepaspectratio]{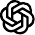}}{GPT-6 Astra} & 38.12 & 33.00 & 21.31 & 15.62 & 38.05 & 32.50 & 46.37 & 37.33 & 46.74 & 46.56\\
EmbodiedEvo~\citep{li2026embodiedevo} & Agent & \agentmodel{\includegraphics[width=1.1em,height=1.1em,keepaspectratio]{figures/logos/openai.pdf}}{GPT-6 Astra} & 43.40 & 36.38 & 35.22 & 30.83 & 25.15 & 16.25 & 33.83 & 21.75 & 79.40 & 76.67\\
JoyAI-VL~\citep{robodojo2026leaderboard} & Agent & \agentmodel{\includegraphics[width=1.1em,height=1.1em,keepaspectratio]{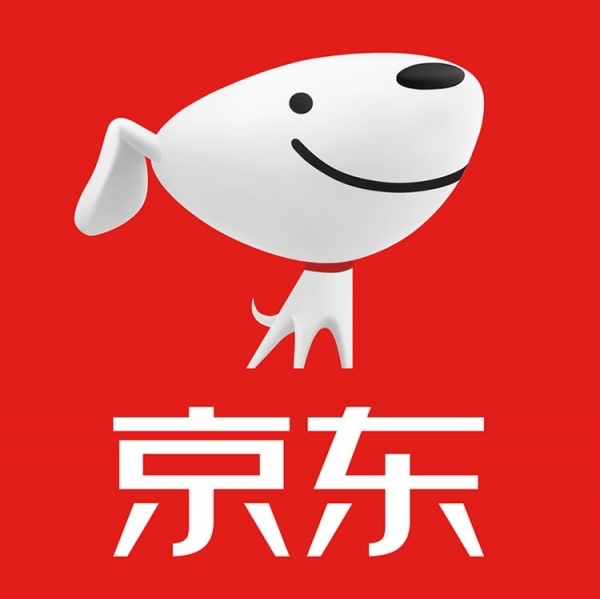}}{JoyAI-VL} & 48.67 & 41.21 & 31.13 & 26.84 & 44.32 & 36.00 & 40.46 & 26.00 & 78.77 & 76.00\\
HexaShell-Preview~\citep{gao2026hexashell} & Agent & \agentmodel{\includegraphics[width=1.1em,height=1.1em,keepaspectratio]{figures/logos/openai.pdf}}{GPT-6 Astra} & 51.98 & 44.75 & 39.22 & 34.50 & 41.25 & 32.00 & 42.91 & 31.50 & 84.53 & 81.00\\
PyRUA-Lean~\citep{si2026pyrua} & Agent & \agentmodel{\includegraphics[width=1.1em,height=1.1em,keepaspectratio]{figures/logos/openai.pdf}}{GPT-6 Astra} & 53.94 & 48.37 & 48.27 & 43.17 & 44.77 & 38.25 & 54.30 & 43.75 & 68.40 & 68.33\\
SenseNova-RoboRSI~\citep{opensensenova2026roborsi} & Agent + policy & \agentmodel{\includegraphics[width=1.1em,height=1.1em,keepaspectratio]{figures/logos/openai.pdf}}{GPT-6 Astra} & 57.10 & 49.17 & 54.87 & 48.84 & 40.16 & 32.00 & 66.41 & 52.50 & 66.97 & 63.33\\
GO-3 Nano Preview~\citep{agibot2026go3} & Agent + policy & \agentmodel{\includegraphics[width=1.1em,height=1.1em,keepaspectratio]{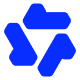}}{Qwen 3.5-2B} & 61.95 & 56.71 & 36.45 & 33.67 & 78.65 & 76.00 & 68.21 & 53.50 & 64.50 & 63.67\\
Agent-as-Policy~\citep{jia2026agentpolicy} & Agent & \agentmodel{\includegraphics[width=1.1em,height=1.1em,keepaspectratio]{figures/logos/openai.pdf}}{GPT-6 Astra} & 63.46 & 54.42 & 60.63 & 56.17 & 51.92 & 44.75 & 52.56 & 31.75 & 88.75 & 85.00\\
Q0-Preview~\citep{qoo2026q0} & Agent & \agentmodel{\includegraphics[width=1.1em,height=1.1em,keepaspectratio]{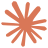}}{Claude Opus 5.5} & 73.20 & 67.34 & 64.00 & 58.67 & 65.30 & 58.50 & 69.80 & 58.50 & 93.68 & 93.67\\
SOLVE~\citep{robodojo2026leaderboard} & Agent & \agentmodel{\includegraphics[width=1.1em,height=1.1em,keepaspectratio]{figures/logos/openai.pdf}}{GPT-6 Astra} & \textbf{79.50} & \textbf{74.96} & \textbf{66.92} & \textbf{63.02} & \textbf{83.59} & \textbf{81.50} & \textbf{72.65} & \textbf{61.00} & \textbf{94.83} & \textbf{94.33}\\
\midrule
\rowcolor{RSIpanelAlt}\multicolumn{13}{@{}l}{\grouphead{Generalist Agents}}\\
GPT-5.5~\citep{robodojo2026leaderboard} & Agent & \agentmodel{\includegraphics[width=1.1em,height=1.1em,keepaspectratio]{figures/logos/openai.pdf}}{GPT-5.5} & 0.70 & 0.42 & 0.20 & 0.00 & 0.42 & 0.00 & 0.51 & 0.00 & 1.67 & 1.67\\
DeepSeek V4.1 Flash~\citep{robodojo2026leaderboard} & Agent & \agentmodel{\includegraphics[width=1.1em,height=1.1em,keepaspectratio]{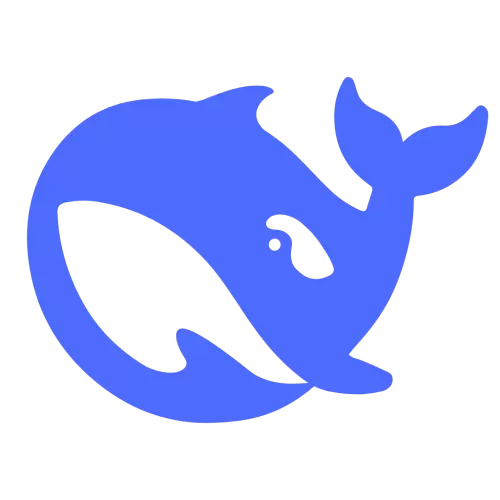}}{DeepSeek V4.1 Flash} & 2.12 & 0.84 & 2.42 & 1.67 & 1.75 & 0.00 & 2.12 & 0.00 & 2.17 & 1.67\\
GPT-6 Astra~\citep{zhang2026gpt6robot} & Agent & \agentmodel{\includegraphics[width=1.1em,height=1.1em,keepaspectratio]{figures/logos/openai.pdf}}{GPT-6 Astra} & 27.63 & 20.36 & 33.36 & 30.50 & 12.65 & 4.00 & 21.45 & 8.25 & 43.04 & 38.67\\
\rsi{}-preview~\citep{manifold2026worldscaper2si} & Agent + policy & \agentmodel{\includegraphics[width=1.1em,height=1.1em,keepaspectratio]{figures/logos/openai.pdf}}{GPT-6 Astra} & 45.93 & 37.31 & 42.95 & 35.83 & 23.51 & 15.50 & 51.48 & 34.25 & 65.78 & 63.67\\
Fable 5.2$^{\dagger}$~\citep{anthropic2026fable} & Agent & \agentmodel{\includegraphics[width=1.1em,height=1.1em,keepaspectratio]{figures/logos/claude.png}}{Claude Fable 5.2} & 64.90 & \textemdash & \textemdash & \textemdash & \textemdash & \textemdash & \textemdash & \textemdash & \textemdash & \textemdash\\
\rowcolor{RSIpanel}\rsi{} (ours)$^{\ddagger}$ & Agent + policy & \agentmodel{\includegraphics[width=1.1em,height=1.1em,keepaspectratio]{figures/logos/openai.pdf}}{GPT-6 Astra} & \textbf{70.85} & \textbf{63.13} & \textbf{62.88} & \textbf{55.00} & \textbf{60.88} & \textbf{55.00} & \textbf{68.00} & \textbf{52.50} & \textbf{91.67} & \textbf{90.00}\\
\bottomrule
\end{tabularx}

\end{table}

\subsection{Main Experiments}
\label{sec:aggregate}

With one prompt and one library serving all 46 variants, we achieve \textbf{\FinalScore{} Score} and \textbf{\FinalSR\% SR}. Our system has the highest Overall Score \emph{within the generalist comparison set reported in Table~\ref{tab:leaderboard}}. Here, the external entries in that group are those without task-specific-design or privileged-information flags in the leaderboard data used for the table; \rsi{} is grouped by its shared design, with one prompt and library and no task-specific branches. The comparison covers the table's recorded entries and four-category aggregate.

Against the reported GPT-6 Astra agent baseline, which uses the same reasoning model, Score rises from 27.63 to 70.85 (\textbf{+43.22}) and SR from 20.36\% to 63.13\% (\textbf{3.1 times}). \rsi{} exceeds Fable 5.2\textquotesingle s provider-reported 64.90 Score by 5.95 points, the earlier \rsi{}-preview release (WorldScape-\rsi{})~\citep{manifold2026worldscaper2si} by 24.92, and WALL-OSS-1.0-lite, the strongest standalone policy in this table, by 22.80. SR reaches \FinalMemSRTwo\% on Memory, \FinalGenSRTwo\% on Generalization and Precision, and \FinalLHSRTwo\% on Long-Horizon.

\paragraph{Shared capability across task families}
The same prompt and library serve all 46 variants, so the aggregate measures the reach of one shared execution system. The comparison with the reported GPT-6 Astra agent measures a system-level gain with a common reasoning model; the initial-to-final comparison below measures improvement over the configured starting student. Memory success reaches 90.00\%, while Long-Horizon remains at 52.50\%, showing that shared performance still varies substantially with task demands. The following ablations examine which forms of experience contribute to these differences and to transfer.

\subsection{Harness Evolution and Unseen-Task Generalization}
\label{sec:iteration}\label{sec:transfer}\label{sec:open_transfer}
\begin{figure}[t]
\centering
\begin{minipage}[t]{0.495\linewidth}
\centering\includegraphics[width=\linewidth]{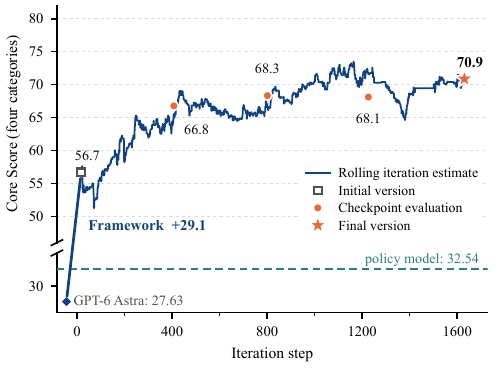}\\[-0.3em]
{\small\textbf{(a) RoboDojo aggregate performance}}
\end{minipage}\hfill
\begin{minipage}[t]{0.495\linewidth}
\centering\includegraphics[width=\linewidth]{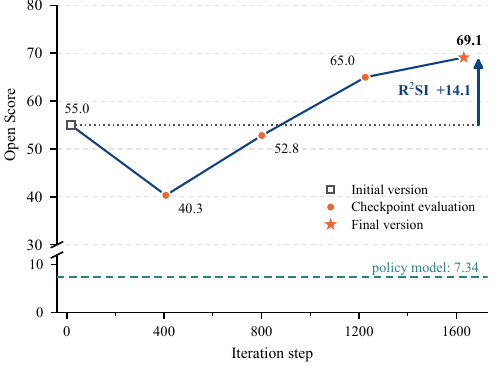}\\[-0.3em]
{\small\textbf{(b) Unseen Open-task transfer}}
\end{minipage}
\caption{\textbf{Harness evolution and unseen-task generalization.} Both panels use the non-Open iteration axis. (a)~The rolling aggregate updates as selected tasks are observed; markers show milestone evaluations and the diamond the published GPT-6 Astra agent. (b)~Open transfer rises from the early 40.31 minimum to 69.13; segments connect measured milestones. Stars mark the final frozen student. Dashed lines show the standalone \policyname{} (\PolicyCoreScore{} Overall; \PolicyOpenScore{} Open). The axis breaks omit Scores 35--46 in (a) and 12--30 in (b).}
\label{fig:iteration_progress}\label{fig:iteration_core}\label{fig:open_iteration}
\end{figure}

\paragraph{Aggregate progress}
Figure~\ref{fig:iteration_progress}(a) traces the student over the non-Open iteration pool (one step per completed execution); the rolling estimate keeps each variant's latest five scores, averages categories equally, and carries forward unobserved variants. Independent milestone evaluations rise from 56.69 to \FinalScore{} (\textbf{+14.16}), and the final rolling estimate of 71.21 lies within 0.36 points of the frozen score on held-out layouts. The trajectory follows the jointly evolving harness and reasoning schedule. Thus, the 14.16-point increase measures improvement of the shared system as a whole; the paired ablations below isolate the effects of retrieved references and textual guidance.

\paragraph{Transfer during iteration}
Open tasks never enter reflection, revision, or version selection, and milestone evaluations on them serve only as transfer probes; the frozen system uses its shared library without target-task updates or same-instruction references. On the shared non-Open iteration axis (Figure~\ref{fig:iteration_progress}(b)), Open Score is 55.00 for the initial system, dips to 40.31 at step 407, and then climbs to 52.81 at step 801, 65.00 at step 1,226, and \textbf{69.13} at step 1,630, \textbf{14.13 points} above the initial system. The early decline and subsequent recovery show that transfer can lag behind progress on the iteration pool. Open milestones measure this behavior independently of the comparisons that guide revision. Across all eight Open tasks the final system reaches \textbf{69.13 Score} and \textbf{60.00\% SR}, with every reference drawn from a different instruction and supplying images only.

\subsection{Ablating Shared Experience}
\label{sec:ablation}
We ablate both forms of shared experience: retrieved demonstrations and shared text guidance. For guidance, we define two groups of always-loaded text skills. Group A holds grasping, placement, pushing, pressing and fitting, and turning and tilting guidance; group B holds planning and step economy, timing and moving targets, two-arm roles, and learned-policy delegation. Each text ablation removes four entries with retrieval and everything else fixed; the ICL ablation disables the retrieved reference while all guidance and executable capabilities remain. Every row is matched by task and initial condition against the paired full-system row of Table~\ref{tab:ablation}.

\begin{table}[t]
\centering\small
\caption{\textbf{Functional contributions of shared text guidance and retrieved demonstrations} under the paired-ablation protocol (Score 0--100; Overall as in Table~\ref{tab:leaderboard}). Group A: manipulation guidance; group B: planning, timing, coordination, and delegation guidance; both with tools, retrieval, and model settings unchanged. Without ICL reference: retrieved reference disabled, all guidance and tools unchanged. Shading marks Score changes relative to the full system: amber for a loss of at least ten points, teal for a gain of at least four.}
\label{tab:ablation}
\setlength{\tabcolsep}{3pt}
\newcommand{\dn}{\cellcolor{RSIamberL}}\newcommand{\up}{\cellcolor{RSItealL}}
\begin{tabularx}{\linewidth}{@{}l*{6}{>{\raggedleft\arraybackslash}X}@{}}
\toprule
Variant (Score) & Overall & General\-ization & Precision & Long-Horizon & Memory & Open\\\midrule
Full system, paired control & 68.09 & 61.11 & 52.71 & 66.88 & 91.67 & 75.00\\
Without group A & 68.11 & \dn 49.24 & \up 69.79 & 67.29 & 86.11 & \dn 57.71\\
Without group B & 65.42 & 60.90 & 48.54 & \up 71.67 & \dn 80.56 & \dn 61.67\\
\midrule
Without ICL reference & 64.51 & 59.31 & 46.88 & 60.21 & 91.67 & 74.79\\
\bottomrule
\end{tabularx}

\end{table}

Removing group B lowers overall Score by 2.67. Memory falls by 11.11 points and Precision by 4.17, while Long-Horizon improves by 4.79. Removing group A changes overall Score by just $+0.02$. Precision gains 17.08 points, while Generalization loses 11.88. The loss is concentrated on randomized layouts, where Score falls from 61.25 to 43.75. On Open tasks, removing group A or B lowers Score by 17.29 or 13.33 points, respectively.

Disabling the retrieved ICL reference lowers overall Score by 3.58, with the largest losses on Precision (5.83 points) and Long-Horizon (6.67 points). Memory is unchanged, and Open changes by $-0.21$ points. All Open references come from other instructions and supply only images.

The results show why we separate task examples from reusable rules. References help most on Precision and Long-Horizon tasks, where same-instruction examples are available. Shared manipulation guidance helps most when layouts or instructions change, and planning and delegation guidance contributes to Memory and Open performance. Opposing effects across task families can cancel in Overall Score, as they do for group A. Every ablation retains the same executable tools, so these comparisons concern how examples and textual guidance influence their use.

\subsection{Direct Embodiment Transfer}
\label{sec:robocasa}
We transfer the initial and evolved harnesses from RoboDojo's dual ARX X5 arms to a single Franka Panda in RoboCasa365, a MuJoCo-based kitchen simulation benchmark~\citep{nasiriany2026robocasa365}. Both receive the same adaptation of kinematics, cameras, and control interfaces and use native geometric tools; demonstration retrieval and the reactive policy model are disabled. The shared interface adaptation uses no target-task execution feedback, and both harnesses are deployed directly after this adaptation without further task-specific optimization. This comparison evaluates the transferred procedural harness on ten atomic and multi-stage kitchen tasks under matched initial conditions. Success requires a returned score of at least 100.

Success rises from \textbf{62\% to 72\%} (Table~\ref{tab:robocasa_transfer}). Multi-stage composite tasks combine several operations toward a kitchen goal; their mean success rises by 17.5 percentage points, with gains on arranging objects and grouping them by category. Articulated manipulation involves moving constrained parts such as cabinet doors, drawers, and a mixer's hinged head. Its mean rises by 10.0 points: cabinet and mixer-head opening improve, while drawer opening regresses. Foundational transport and activation tasks involve moving objects or activating a device; this group remains at 100\% in both conditions.

The largest gains occur on multi-stage tasks that require coordinating several operations. Shared skills specify when to advance, verify outcomes, or recover, and the adapted interface supplies the robot-specific geometry and control. The drawer regression shows that transfer varies by operation. With retrieval and policy calls disabled in both conditions, the ten-point increase measures the combined effect of the retained guidance and tools after the same interface adaptation.

\begin{table}[t]
\centering\small
\caption{\textbf{Transfer to RoboCasa365.} Initial and evolved harnesses on a single Franka Panda, matched tasks and initial conditions; Policy model and RoboDojo retrieval disabled. Group rows average their member tasks; Overall weights all ten tasks equally. SR in \%;  $\Delta$ in percentage points.}
\label{tab:robocasa_transfer}
\setlength{\tabcolsep}{5pt}\renewcommand{\arraystretch}{1.15}
\begin{tabularx}{\linewidth}{@{}>{\raggedright\arraybackslash}p{0.54\linewidth}*{3}{>{\centering\arraybackslash}X}@{}}
\toprule
Task group & Initial & Evolved & $\Delta$ (pp)\\\midrule
Multi-stage composite & 45.0 & 62.5 & +17.5\\
Articulated manipulation & 46.7 & 56.7 & +10.0\\
Foundational transport/activation & 100.0 & 100.0 & 0.0\\
\midrule
\textbf{Overall (all tasks)} & \textbf{62.0} & \textbf{72.0} & \textbf{+10.0}\\
\bottomrule
\end{tabularx}

\end{table}

\FloatBarrier
\section{Conclusion}
\label{sec:conclusion}

We present \rsi{} for cross-task self-improvement, turning local robot trials into revisions shared by later tasks. We separate retrieved task examples from persistent skills, ground their execution in a hierarchy of physical tools and feedback, and use cross-episode comparisons to abstract and retain shared updates. On RoboDojo, we improve Overall Score from 56.69 to \FinalScore{} and achieve 60.00\% success on eight tasks held out from iteration. After the same interface adaptation to a single Franka Panda in RoboCasa365, we raise success from 62\% with the initial harness to 72\% with the evolved harness. Our results show that procedures accumulated through local trials can improve a shared agent and remain useful when tasks, scenes, and robot interfaces change.

\FloatBarrier
{\small
\bibliographystyle{plainnat}
\bibliography{references,robodojo_rag_section/references}
}
\end{document}